\pdfoutput=1
\documentclass[letterpaper]{article}
\usepackage{aaai2027}
\usepackage[hyphens]{url}
\usepackage{graphicx}
\usepackage{natbib}
\usepackage{caption}
\usepackage{amsmath}
\usepackage{amssymb}
\usepackage{booktabs}

\usepackage{algorithm}
\usepackage{algorithmic}
\DeclareCaptionStyle{ruled}{labelfont=normalfont,labelsep=colon,strut=off}
\usepackage{makecell}

\copyrighttext{Accepted at the 41st Annual AAAI Conference on Artificial \mbox{Intelligence} (AAAI-27).}

\newtheorem{observation}{Observation}

\title{EWC-IA3: Adapter Geometry Determines Forgetting in Continual Parameter-Efficient Fine-Tuning}
\author{
    Xiaoyan Li\textsuperscript{\rm 1,\rm 2},
    Lanpei Li\textsuperscript{\rm 1,\rm 3},
    Massimo Coppola\textsuperscript{\rm 3},
    Vincenzo Lomonaco\textsuperscript{\rm 2},
    Antonio Carta\textsuperscript{\rm 1}
}
\affiliations{
    \textsuperscript{\rm 1}Department of Computer Science, University of Pisa, Pisa, Italy\\
    \textsuperscript{\rm 2}Department of AI, Data and Decision Sciences, Luiss Guido Carli University, Rome, Italy\\
    \textsuperscript{\rm 3}Institute of Information Science and Technologies ``Alessandro Faedo'' (ISTI),\\
    National Research Council of Italy (CNR), Pisa, Italy\\
    x.li7@studenti.unipi.it, \{lanpei.li, massimo.coppola\}@isti.cnr.it, vlomonaco@luiss.it, antonio.carta@unipi.it
}

\begin{document}

\maketitle

\begin{abstract}
Continual PEFT methods often treat forgetting as a standalone problem, adding mechanisms to isolate task updates while largely overlooking adapter parameterization. We find that pretrained models naturally exhibit a diagonal-dominant activation-space Fisher, which should reduce cross-task interference. Unfortunately, we show that LoRA induces interference through the cross-factor coupling of its parameterization. Instead, the diagonal-dominant Fisher structure of the pretrained model is preserved by IA$^3$, maintaining the favorable geometry of pretrained features. When IA$^3$ is trained sequentially, it does not introduce additional cross-task interference, even without an explicit interference-control mechanism. On the 100-task ImageNet-R stream, IA$^3$ adapted sequentially (Seq-IA$^3$) reaches 65.21\% accuracy, close to the strongest continual learning baseline at 66.62\%. Furthermore, the diagonal-dominant Fisher structure of IA$^3$ aligns naturally with EWC's diagonal approximation; incorporating EWC enables IA$^3$ to further improve accuracy to 72.02\% on the same benchmark stream. In vision-language experiments, it achieves the strongest continual learning performance while retaining zero-shot transfer capabilities. Overall, this paper shows that \emph{parameterization matters in continual learning, and suboptimal PEFT adapters can increase forgetting by adding parameter coupling}. Code is available at \url{https://github.com/atlas-luiss/EWC-IA3}.
\end{abstract}

\section{Introduction}

Continual learning with large pretrained models requires adapting to new tasks over time without losing knowledge acquired earlier in the stream \citep{bell2025hhai,quarantiello2026winter}. Parameter-efficient fine-tuning (PEFT) reduces adaptation costs by freezing the pretrained backbone and optimizing a small set of additional parameters. Many continual PEFT methods limit interference through prompt pools, task-specific adapters, routing mechanisms, or separated low-rank subspaces \citep{wang2022learning,wang2022dualprompt,smith2023coda,wang2023olora,liang2024inflora}. Although effective, these approaches introduce task-dependent components whose storage or inference cost increases with the number of tasks. Maintaining a single fixed-size adapter throughout the stream avoids parameter expansion, but sequentially updating shared parameters causes later tasks to overwrite representations learned for earlier ones.

\begin{figure}[t]
\centering
\includegraphics[width=\columnwidth]{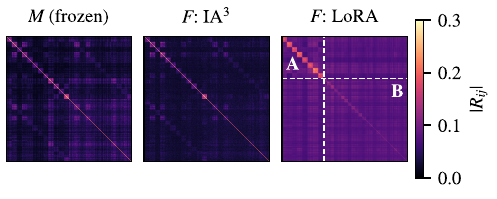}
\caption{Fisher structure induced by adapter parameterization. Absolute normalized Fisher entries for the frozen representation, IA$^3$, and LoRA at the key and value projections of block 6 in ViT-B/16 on CIFAR-100. The IA$^3$ Fisher retains the diagonal-dominant structure of the frozen representation. The dashed boundaries in the LoRA Fisher separate the parameters of $A$ and $B$, revealing strong within-factor and cross-factor coupling.}
\label{fig:fisher-geometry}
\end{figure}

Parameter regularization, such as Elastic Weight Consolidation (EWC), offers a natural way to mitigate this overwriting by penalizing changes to parameters important to preceding tasks \citep{kirkpatrick2017overcoming}. However, EWC evaluates parameter importance using a diagonal Fisher matrix, ignoring off-diagonal coupling. Its effectiveness over a shared adapter therefore depends on whether individual parameter coordinates capture the relevant loss curvature. Under PEFT, the parameter-space Fisher is determined by the adapter Jacobian, which pulls the activation-space Fisher into parameter space.

In this paper, we \emph{study how an adapter's parameterization shapes forgetting in continual PEFT through the parameter-space geometry it induces}. First, we show that pretrained Transformer representations exhibit a diagonal-dominant activation-space Fisher, a favorable structure for continual learning. We prove that the coordinate-wise activation scaling of IA$^3$ \citep{NEURIPS2022_0cde695b} yields a diagonal Jacobian that preserves this structure, making diagonal EWC a faithful approximation of its loss curvature. In contrast, LoRA represents weight updates through matrix factorization \citep{hu2022lora}, coupling its trainable factors and introducing strong off-diagonal interactions (Figure~\ref{fig:fisher-geometry}) that cause more interference during training and cannot be captured by the diagonal EWC penalty.

Our Fisher-based analysis also clarifies how forgetting accumulates as a shared adapter is updated sequentially across a task stream. Forgetting on a prior task stems from two sources: the individual parameter displacements from each subsequent task, and the pairwise interference between those updates. If subsequent updates repeatedly pulled in the same direction, this cross-task interference would compound quadratically over time, rapidly amplifying forgetting. For IA$^3$ adapted sequentially (Seq-IA$^3$), however, this aggregate interference is negative, as subsequent updates tend to fluctuate around the inherited adaptation rather than pulling persistently in a common direction. Consequently, cross-task interference does not amplify forgetting, meaning that controlling individual Fisher-weighted displacements alone is sufficient to prevent long-term task drift.

Grounded in these structural and dynamic insights, we introduce EWC-IA$^3$, a fixed-size continual adaptation method that applies online diagonal EWC to a single IA$^3$ log-scale vector. After each task, its diagonal Fisher information is accumulated recursively, maintaining a task-independent $O(P)$ memory footprint without retaining preceding-task data or task-specific adapters. Crucially, IA$^3$'s multiplicative structure enables the empirical Fisher to be computed exactly, per example, within a single standard backward pass. Standard EWC implementations often resort to batch-gradient approximations, where averaging gradients across a minibatch before squaring causes opposite-signed gradients to cancel, artificially shrinking Fisher values and requiring large, stream-dependent regularization strengths ($\lambda$) to compensate. By preventing gradient cancellation, our per-example estimator avoids this artificial scale shift, substantially reducing the hyperparameter search required to select $\lambda$ across task streams.

We evaluate EWC-IA$^3$ across vision and vision-language continual learning streams constructed from CIFAR-100, ImageNet-R, and ImageNet-A. Reflecting that its sequential updates do not compound cross-task interference, unregularized Seq-IA$^3$ is already competitive with specialized continual learning baselines despite using no replay or task-specific parameter expansion. Adding diagonal EWC consolidation consistently reduces forgetting, allowing EWC-IA$^3$ to achieve the highest final average accuracy among continual learning methods across all six vision settings. On our longest stream, ImageNet-R with $100$ tasks, EWC-IA$^3$ reaches $72.02\%$ accuracy with a single fixed $0.08$M-parameter adapter, exceeding the strongest baseline by $5.40$ percentage points ($66.62\%$). Furthermore, when applied to both encoders of CLIP, EWC-IA$^3$ improves continual learning performance while maintaining zero-shot transfer on held-out datasets.

Our contributions are:
\begin{itemize}
    \item We derive how adapter Jacobians dictate parameter-space Fisher structure, demonstrating that IA$^3$ preserves the diagonal-dominant Fisher of pretrained representations while LoRA introduces cross-factor parameter coupling.
    \item We decompose Seq-IA$^3$ forgetting into individual-update and pairwise-interference terms, and show empirically that the interference does not compound for Seq-IA$^3$, bounding long-term task drift.
    \item We introduce EWC-IA$^3$, a fixed-size continual adaptation method with single-pass per-example Fisher estimation, establishing state-of-the-art performance and zero-shot preservation on vision and vision-language benchmarks.
\end{itemize}

\section{Related Work}
\label{sec:related}

\textbf{Continual PEFT.}
Continual PEFT methods commonly reduce interference by separating the adaptations used by different tasks. Prompt-based methods maintain pools or structured decompositions of prompts, including L2P, DualPrompt, CODA-Prompt, and S-Prompts \citep{wang2022learning,wang2022dualprompt,smith2023coda,wang2022sprompts}. Low-rank methods organize successive updates in separate or constrained adaptation subspaces: O-LoRA and InfLoRA constrain the subspaces used by different tasks \citep{wang2023olora,liang2024inflora}, whereas HiDe-LoRA maintains task-specific LoRA modules and selects among them through task-identity inference \citep{wang2025hidepet}. In contrast, STABLE trains a single shared module and limits its parameter drift at the optimizer level \citep{li2026stable}, motivated by the stability gap after task switches \citep{delange2023continual,soutif2023improving}. Most existing continual PEFT methods therefore rely on prompts or low-rank updates \citep{coleman2026parameter}; multiplicative adapters such as IA$^3$, originally introduced for few-shot adaptation, remain largely unexplored in continual learning.

\textbf{Regularization-based Methods.}
Regularization-based continual learning methods retain a shared parameter set and penalize changes to parameters important to preceding tasks. EWC estimates parameter importance with the diagonal Fisher information \citep{kirkpatrick2017overcoming}; subsequent methods mainly differ in how importance is estimated or accumulated across the task sequence \citep{zenke2017continual,aljundi2018memory,schwarz2018progress}. EWC-LoRA shows that this diagonal approximation is inadequate for LoRA's factors and instead estimates importance in the full-dimensional update space \citep{zheng2026ewclora}.

\textbf{Continual Learning with Vision-Language Models.}
Continual adaptation of vision-language models adds the requirement of retaining the pretrained model's zero-shot transfer. Existing CLIP methods address this trade-off with specialized modules, feature transformations, routing, or inference procedures. MoE4CL expands CLIP with mixture-of-experts adapters and a distribution-aware selector \citep{yu2024moe}. CLAP4CLIP performs probabilistic fine-tuning with task-specific modules over visual-guided text features \citep{jha2024clap}. RAPF uses textual features to adjust representations for new classes and merges adapters through decomposed parameter fusion \citep{huang2024rapf}. ENGINE adds external visual and textual knowledge and reranks predictions at inference \citep{zhou2025engine}, while MindTheGap preserves CLIP's modality gap and compensates with a classifier trained on frozen visual features \citep{huang2025mind}.

While researchers have focused on different methods to counteract forgetting, there has been little investigation into whether forgetting might originate from the adapter itself. These methods isolate, constrain, or penalize the updates of successive tasks, but take the adapter as given. Yet adapters differ in how their parameters interact, and this may determine how much a new task disturbs earlier ones. Choosing an adapter is therefore not only a matter of efficiency: forgetting may be tied, more closely than expected, to the adapter's geometry.

\section{Adapter Parameterization and Forgetting in Continual Learning}
\label{sec:geometry}

In this section, we analyze forgetting in continual PEFT through the Fisher information of the loss. Section \ref{sec:geometry-curvature} motivates the Fisher as the main tool to analyze and prevent forgetting, and introduces the activation-space Fisher $M$ and the parameter-space Fisher $F_\theta$. Then, Section \ref{sec:formulations} discusses the diagonal dominance of pretrained Transformers and the Fisher structures of IA$^3$ and LoRA, proving that LoRA introduces cross-factor coupling, which can increase forgetting and make forgetting control more challenging. Finally, Section \ref{sec:cross-task-drift} shows that cross-task interference tends to cancel in IA$^3$ adapters.

\paragraph{Preliminaries.} We consider a stream of $T$ tasks $\{\mathcal D_t\}_{t=1}^{T}$, with task $t$ providing labeled data $\mathcal D_t=\{(x_n,y_n)\}_{n=1}^{N_t}$. A frozen pretrained backbone is adapted by a small set of trainable parameters $\theta$ and trained \emph{sequentially}: on task $t$ we minimize the task loss $\ell_t(\theta)$ starting from the parameters inherited from task $t-1$, without access to the data of earlier tasks. The goal is to limit forgetting, retaining performance on all previously seen tasks while adapting to each new one.

IA$^3$ rescales a backbone activation $h$ channel-wise through a log-scale vector $a$,
\begin{equation}
\tilde h_i = \exp(a_i)\,h_i,
\label{eq:ia3-formulation}
\end{equation}
with trainable parameters $\theta=a$. 

LoRA augments a frozen linear projection $W_0$ with a low-rank update on its input $x$,
\begin{equation}
\tilde h = W_0 x + BAx,
\qquad A\in\mathbb{R}^{r\times d_{\mathrm{in}}},\; B\in\mathbb{R}^{d_{\mathrm{out}}\times r},
\label{eq:lora-formulation}
\end{equation}
with trainable parameters $\theta=\{A,B\}$. In both cases $\tilde h$ denotes the adapted activation.

\subsection{Forgetting Through the Adapter Jacobian}
\label{sec:geometry-curvature}

Let $\ell_s(\theta)$ denote the loss of task $s$, and let $\theta^{(s)}$ be the converged solution obtained by optimizing that task. A later update displaces the parameters from $\theta^{(s)}$ by $\Delta\theta$. The resulting change in the task-$s$ loss is
\begin{equation}
\Delta\ell_s
=
\ell_s\!\left(\theta^{(s)}+\Delta\theta\right)
-
\ell_s\!\left(\theta^{(s)}\right).
\end{equation}

A second-order Taylor expansion around $\theta^{(s)}$ gives
\begin{equation}
\Delta\ell_s
\approx
\nabla\ell_s\!\left(\theta^{(s)}\right)^\top\Delta\theta
+
\frac{1}{2}
\Delta\theta^\top
H_s
\Delta\theta.
\end{equation}

Because $\theta^{(s)}$ is the converged solution for task $s$, the first-order term vanishes, giving
\begin{equation}
\Delta\ell_s
\approx
\frac{1}{2}
\Delta\theta^\top
H_s
\Delta\theta.
\end{equation}

Using the empirical Fisher $F^{(s)}$ on $\mathcal D_s$ as a positive-semidefinite surrogate for the local Hessian $H_s$ \citep{amari1998natural,martens2020new,urettini2025online} yields
\begin{equation}
\Delta\ell_s
\approx
\frac{1}{2}
\Delta\theta^\top
F^{(s)}
\Delta\theta.
\label{eq:master}
\end{equation}

To see how adapter parameterization shapes this matrix, let $\ell$ denote the loss on a single example, $\tilde h$ the adapted activation, and $J_\theta=\partial\tilde h/\partial\theta$ its Jacobian with respect to $\theta$. Writing $g=\nabla_{\tilde h}\ell$ for the per-example activation gradient, the chain rule gives
\begin{equation}
\nabla_\theta\ell
=
J_\theta^\top g.
\end{equation}
Taking expectations over the data defines the activation-space Fisher
\begin{equation}
M
=
\mathbb{E}\!\left[g g^\top\right]
\end{equation}
and the parameter-space Fisher
\begin{equation}
F_\theta
=
\mathbb{E}\!\left[\nabla_\theta\ell\,\nabla_\theta\ell^\top\right]
=
\mathbb{E}\!\left[J_\theta^\top g g^\top J_\theta\right],
\label{eq:jmj}
\end{equation}
with $F^{(s)}$ obtained by evaluating $F_\theta$ over $\mathcal D_s$ at $\theta^{(s)}$. The activation-space Fisher $M$ describes the local curvature of the representation, while the Jacobian $J_\theta$ determines how each example's gradient is pulled back into parameter space.

\subsection{IA$^3$ and LoRA Induce Different Fisher Structures}
\label{sec:formulations}

Let $M$ denote the activation-space Fisher of the frozen pretrained Transformer, and define its normalized entries as
\begin{equation}
R_{ij}^{M}
=
\frac{M_{ij}}{\sqrt{M_{ii}M_{jj}}}.
\label{eq:normalized-backbone-fisher}
\end{equation}

\begin{observation}[Diagonal-Dominant Fisher]
\label{as:diag}
The activation-space Fisher of the frozen pretrained Transformer satisfies
\begin{equation}
\left|R_{ij}^{M}\right| \ll 1,
\qquad i \neq j.
\label{eq:backbone-diagonal-dominance}
\end{equation}
\end{observation}

Small off-diagonal entries mean that activation gradients along different coordinates are nearly uncorrelated, so perturbations to different channels interact weakly in the local loss curvature. Related curvature analyses have likewise found that pre-activation gradient second moments in modern networks are largely captured by diagonal or direction-independent scaling, including in a vision Transformer \citep{seung2026mean}. In our measurements, this diagonal-dominant structure persists across Transformer depths and activation types (Table~\ref{tab:curvature-depth} in Appendix~\ref{app:fisher-structure}).

For IA$^3$ (Eq.~\eqref{eq:ia3-formulation}), the Jacobian with respect to the log-scale vector $a$ on each example is diagonal,
\begin{equation}
\frac{\partial \tilde h_i}{\partial a_j}
=
\delta_{ij}\exp(a_i)h_i
=
\delta_{ij}\tilde h_i,
\qquad
J_a=\operatorname{Diag}(\tilde h),
\label{eq:ia3-jacobian}
\end{equation}
where $\delta_{ij}$ is the Kronecker delta. Substituting $J_a$ into Eq.~\eqref{eq:jmj} gives
\begin{equation}
F_a
=
\mathbb{E}\!\left[J_a^\top g g^\top J_a\right],
\qquad
(F_a)_{ij}
=
\mathbb{E}\!\left[\tilde h_i\tilde h_j\,g_i g_j\right].
\label{eq:ia3-fisher}
\end{equation}
Because $J_a$ is diagonal on every example, it rescales each activation gradient coordinate-wise without mixing coordinate indices, so IA$^3$ introduces no cross-coordinate mixing. Empirically, $F_a$ retains the diagonal-dominant structure of $M$, as we verify directly in Section~\ref{sec:lora_vs_ia3} (Figure~\ref{fig:fisher-geometry}).

For LoRA (Eq.~\eqref{eq:lora-formulation}), the per-example gradients with respect to the two factors are
\begin{equation}
\nabla_A\ell
=
B^\top g\,x^\top,
\qquad
\nabla_B\ell
=
g\,(Ax)^\top.
\label{eq:lora-jacobians}
\end{equation}
Unlike IA$^3$, where $\partial\ell/\partial a_i=\tilde h_i g_i$ depends only on $g_i$, LoRA distributes each coordinate $g_i$ across row $i$ of $\nabla_B\ell$ and, through $B^\top g$, across $\nabla_A\ell$. Because distinct parameters in $A$ and $B$ share the same components of $g$, their gradients remain correlated even when different coordinates of $g$ are uncorrelated. The parameter-space Fisher therefore has both within-factor and cross-factor coupling, which appear as its blocks for $A$ and $B$,
\begin{equation}
F_{\mathrm{LoRA}}
=
\begin{pmatrix}
F_{AA} & F_{AB} \\
F_{BA} & F_{BB}
\end{pmatrix},
\label{eq:lora-fisher-blocks}
\end{equation}
where $F_{AA}$ and $F_{BB}$ capture coupling within each factor and $F_{AB}=F_{BA}^\top$ captures cross-factor coupling from the product $BA$. While IA$^3$ retains the diagonal-dominant structure of $M$, the LoRA factorization introduces off-diagonal coupling. Under sequential training, updating the same coupled LoRA factors for a later task can overwrite an earlier adaptation through the shared update, causing catastrophic forgetting. In response, methods such as O-LoRA and InfLoRA address this overwrite risk by separating or constraining the subspaces used by successive tasks.

\subsection{Cross-Task Interference under IA$^3$}
\label{sec:cross-task-drift}

For Seq-IA$^3$, let $a^{(t)}$ denote the log-scale vector after learning task $t$, and let $F^{(s)}$ denote the parameter-space Fisher for task $s$. The update introduced by task $t$ is
\begin{equation}
\Delta_t
=
a^{(t)}-a^{(t-1)}.
\label{eq:task-update}
\end{equation}

For a prior task $s$, the total displacement after task $T$ is $\sum_{t>s}\Delta_t$. Substituting this displacement into Eq.~\eqref{eq:master} gives
\begin{equation}
\begin{aligned}
\Delta\ell_s
&\approx
\frac{1}{2}
\left(\sum_{t>s}\Delta_t\right)^\top F^{(s)}
\left(\sum_{t>s}\Delta_t\right) \\
&=
\frac{1}{2}
\sum_{t>s}\Delta_t^\top F^{(s)}\Delta_t
+
\underbrace{\sum_{t>u>s}\Delta_t^\top F^{(s)}\Delta_u}_{\mathcal{I}^{(s)}}.
\end{aligned}
\label{eq:drift-decomp}
\end{equation}

The first term represents the loss increase accumulated from the individual updates, while the second term is the cross-task interference $\mathcal{I}^{(s)}$ between updates from different tasks. If subsequent updates remain aligned under $F^{(s)}$, $\mathcal{I}^{(s)}$ is positive and amplifies the loss increase. Because the number of pairwise terms grows quadratically with the remaining stream length, persistent alignment can compound forgetting even when the individual updates are small.

Under IA$^3$'s diagonal-dominant Fisher (Observation~\ref{as:diag} and Eq.~\eqref{eq:ia3-fisher}), terms between different coordinates ($i\neq j$) are negligible, reducing each pairwise interaction to $\Delta_t^\top F^{(s)}\Delta_u\approx\sum_i F^{(s)}_{ii}\,\Delta_{t,i}\Delta_{u,i}$. Diagonal dominance therefore decouples different coordinates, but because $F^{(s)}_{ii}\ge 0$, it leaves the sign of $\mathcal{I}^{(s)}$ undetermined; that sign depends on whether updates $\Delta_{t,i}$ and $\Delta_{u,i}$ from different tasks push the same coordinate in the same or opposite directions.

\begin{observation}[Non-Compounding Interference]
\label{as:non-compounding}
For the Seq-IA$^3$ updates $\{\Delta_t\}$, the cross-task interference satisfies
\begin{equation}
\mathcal{I}^{(s)}\lesssim 0
\label{eq:non-compounding}
\end{equation}
for nearly all prior tasks $s$.
\end{observation}

We verify this observation empirically in Section~\ref{sec:cross-task-eval}. Intuitively, each IA$^3$ parameter $a_i$ scales a fixed pretrained channel, and a later task begins from the scales inherited from earlier training. When it relies on the same underlying features, the inherited representation already makes those features available, exerting little pressure to move those coordinates further. The remaining update is driven by what the inherited scales do not yet capture, which differs from task to task. Successive updates therefore fluctuate around the inherited adaptation rather than pulling persistently in a common direction, so their interference does not accumulate as the stream grows.

Under Observation~\ref{as:non-compounding},
\begin{equation}
\Delta\ell_s
\lesssim
\frac{1}{2}
\sum_{t>s}\Delta_t^\top F^{(s)}\Delta_t.
\label{eq:task-loss-bound}
\end{equation}

\section{EWC-IA$^3$}
\label{sec:method}

Based on the analysis in Section~\ref{sec:geometry}, we propose EWC-IA$^3$, a regularization-based continual learning method that applies online diagonal EWC to sequential IA$^3$ adaptation. Standard diagonal EWC ignores both cross-task interference and off-diagonal parameter coupling, discarding substantial curvature on coupled parameterizations such as LoRA. For IA$^3$, however, cross-task interference does not compound (Observation~\ref{as:non-compounding}) and the parameter-space Fisher remains diagonal-dominant (Observation~\ref{as:diag}), so the diagonal EWC penalty provides a much tighter approximation of forgetting. Section~\ref{sec:ewc} derives this consolidation objective from the forgetting bound in Section~\ref{sec:geometry}, Section~\ref{sec:fisher} shows how IA$^3$'s multiplicative structure computes the exact per-example diagonal Fisher in a single backward pass, and Section~\ref{sec:training-procedure} summarizes the training procedure.

\subsection{Fisher-Weighted Consolidation}
\label{sec:ewc}

On task $t$, we optimize the adapter $a$ starting from the inherited parameters $a^{(t-1)}$ while seeking to limit forgetting $\sum_{s<t}\Delta\ell_s$ across all completed tasks. Under Observation~\ref{as:non-compounding} (Eq.~\eqref{eq:task-loss-bound}), $\Delta\ell_s$ on each prior task $s<t$ is bounded by the sum of individual-update terms $\tfrac12\sum_{\tau=s+1}^{t}\Delta_\tau^\top F^{(s)}\Delta_\tau$. Because the earlier updates $\Delta_1,\dots,\Delta_{t-1}$ are already fixed when learning task $t$, only the current step $\Delta_t=a-a^{(t-1)}$ depends on $a$. Summing its contribution over all preceding tasks $s<t$ gives the penalty
\begin{equation}
\frac{1}{2}
\sum_{s<t}
\left(a-a^{(t-1)}\right)^{\top}
F^{(s)}
\left(a-a^{(t-1)}\right).
\label{eq:prior-task-contributions}
\end{equation}

Storing or applying the full matrices $F^{(s)}$ is impractical, but because $F^{(s)}$ is diagonal-dominant for IA$^3$ (Observation~\ref{as:diag} and Eq.~\eqref{eq:ia3-fisher}), its off-diagonal entries are small. Neglecting these entries reduces Eq.~\eqref{eq:prior-task-contributions} to the per-coordinate form
\begin{equation}
\frac{1}{2}
\sum_i
\widetilde F_i^{(t-1)}
\left(a_i-a_i^{(t-1)}\right)^2,
\qquad
\widetilde F_i^{(t-1)}=\sum_{s<t}F_{ii}^{(s)},
\label{eq:consolidated-fisher}
\end{equation}
where the consolidated Fisher $\widetilde F^{(t-1)}$ accumulates the diagonal Fisher of every completed task.

Minimizing this penalty alongside the task-$t$ loss $\ell_t(a)$ gives the EWC-IA$^3$ training objective,
\begin{equation}
\mathcal L_t(a)
=
\ell_t(a)
+
\frac{\lambda}{2}
\sum_i
\widetilde F_i^{(t-1)}
\left(a_i-a_i^{(t-1)}\right)^2,
\label{eq:ewc}
\end{equation}
where $\lambda$ balances adaptation to task $t$ against retention of preceding tasks. This recovers the online EWC objective \citep{kirkpatrick2017overcoming,schwarz2018progress} specialized to the IA$^3$ log-scale parameters, penalizing each coordinate $a_i$ in proportion to its accumulated sensitivity $\widetilde F_i^{(t-1)}$ while leaving low-curvature coordinates free to adapt.

After task $t$ converges to $a^{(t)}$, its diagonal Fisher updates the consolidated estimate,
\begin{equation}
\widetilde F_i^{(t)}
=
\widetilde F_i^{(t-1)}
+
F_{ii}^{(t)},
\label{eq:consolidated-fisher-update}
\end{equation}
and $a^{(t)}$ and $\widetilde F^{(t)}$ carry forward to task $t+1$.

\begin{figure*}[t]
\centering
\includegraphics[width=\textwidth]{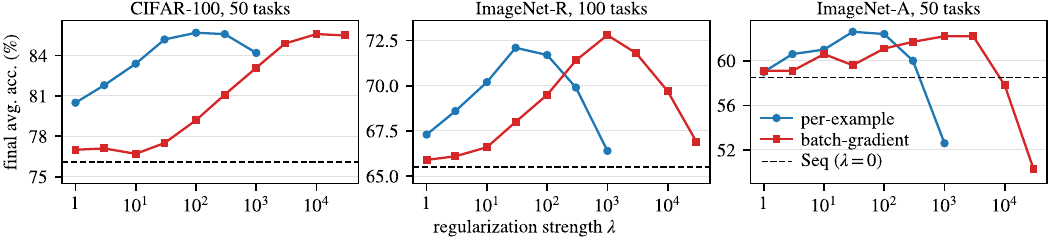}
\caption{Sensitivity to Fisher estimation and regularization strength. Final average accuracy for different values of $\lambda$ under the per-example and batch-gradient estimators on the three long task streams. The dashed line denotes Seq-IA$^3$ with $\lambda=0$.}
\label{fig:lambda}
\end{figure*}

\subsection{Per-Example Fisher Estimation}
\label{sec:fisher}

The empirical Fisher $F_{ii}^{(t)}$ of task $t$ averages the squared per-example gradients $\partial \ell_n/\partial a_i$ evaluated at the learned parameters $a^{(t)}$,
\begin{equation}
F_{ii}^{(t)}
=
\frac{1}{N_t}
\sum_{n=1}^{N_t}
\left(
\frac{\partial \ell_n}{\partial a_i}
\right)^2,
\label{eq:per-example-fisher}
\end{equation}
where $\ell_n$ is the cross-entropy loss on example $n$.

Standard automatic differentiation returns the gradient of the averaged minibatch loss rather than the individual gradients $\partial \ell_n/\partial a_i$, and recovering them generally requires either a separate backward pass per example or specialized backpropagation routines \citep{dangel2020backpack}. A common workaround on a minibatch $\mathcal B$ squares the minibatch-averaged gradient,
\begin{equation}
F_{ii}^{\mathrm{batch}}
=
\left(
\frac{1}{|\mathcal B|}
\sum_{n\in\mathcal B}
\frac{\partial \ell_n}{\partial a_i}
\right)^2.
\label{eq:batch-gradient-fisher}
\end{equation}

By Jensen's inequality,
\begin{equation}
F_{ii}^{\mathrm{batch}}
\leq
\frac{1}{|\mathcal B|}
\sum_{n\in\mathcal B}
\left(
\frac{\partial \ell_n}{\partial a_i}
\right)^2.
\end{equation}

Averaging the gradients before squaring causes opposite-signed gradients across examples to cancel out, so $F_{ii}^{\mathrm{batch}}$ underestimates the empirical Fisher. Compensating for this shrinkage needs a much larger $\lambda$, whose value varies across streams and is expensive to tune over a wide search range.

Instead, IA$^3$'s multiplicative structure gives the exact per-example Fisher from a single standard backward pass. Since $a_i$ scales channel $i$ across the token positions $p$ of example $n$ via $\tilde h_{n,p,i}=\exp(a_i)\,h_{n,p,i}$, the per-example gradient is
\begin{equation}
\frac{\partial \ell_n}{\partial a_i}
=
\sum_p
\tilde h_{n,p,i}
\frac{\partial \ell_n}
{\partial \tilde h_{n,p,i}}.
\label{eq:ia3-per-example-score}
\end{equation}
Because the forward and backward passes on a minibatch already produce $\tilde h_{n,p,i}$ and $\partial \ell_n/\partial \tilde h_{n,p,i}$ for each example $n$, Eq.~\eqref{eq:ia3-per-example-score} yields the exact per-example gradients without per-example backpropagation. Avoiding gradient cancellation removes the artificial scale shift in $\lambda$, so a moderate search grid suffices across task streams (Figure~\ref{fig:lambda}).

\subsection{Training Procedure}
\label{sec:training-procedure}

On each task $t$, we optimize Eq.~\eqref{eq:ewc} with $\ell_t(a)$ set to the cross-entropy loss on $\mathcal D_t$. For class-incremental evaluation in the vision experiments, we maintain a nearest-class-mean (NCM) prototype $\mu_c$ for each observed class $c$ and classify test examples by nearest prototype (vision-language models instead classify directly with CLIP's text embeddings; Section~\ref{sec:setup}). Algorithm~\ref{alg:ewc-ia3} summarizes the procedure.

\begin{algorithm}[t]
\small
\caption{EWC-IA$^3$}
\label{alg:ewc-ia3}
\begin{algorithmic}[1]
\REQUIRE Task stream $\{\mathcal D_t\}_{t=1}^{T}$ and regularization strength $\lambda$
\STATE Initialize $a^{(0)}\gets 0$, $\widetilde F^{(0)}\gets 0$, and $\{\mu_c\}\gets\varnothing$
\FOR{$t=1,\ldots,T$}
    \STATE Starting from $a^{(t-1)}$, minimize the EWC objective $\mathcal L_t(a)$ in Eq.~\eqref{eq:ewc} to obtain $a^{(t)}$
    \STATE Compute the diagonal entries $F_{ii}^{(t)}$ from the per-example IA$^3$ gradients via Eqs.~\eqref{eq:per-example-fisher} and~\eqref{eq:ia3-per-example-score}
    \STATE $\widetilde F_i^{(t)}\gets\widetilde F_i^{(t-1)}+F_{ii}^{(t)}$
    \STATE Update the NCM prototypes for the classes observed in $\mathcal D_t$
\ENDFOR
\STATE \textbf{Output:} the trained adapter $a^{(T)}$ and the NCM class prototypes
\end{algorithmic}
\end{algorithm}

Let $P$ be the number of IA$^3$ parameters. Aside from the class prototypes, EWC-IA$^3$ maintains only a single $P$-dimensional adapter vector and a single $P$-dimensional diagonal Fisher vector, each updated in place after every task. It retains no past data or per-task adapters, so this memory is $O(P)$, independent of the number of tasks.

\section{Experiments}
\label{sec:experiments}

\subsection{Experimental Setup}
\label{sec:setup}

\begin{table*}[t]
\centering
\small
\setlength{\tabcolsep}{3.5pt}
\begin{tabular}{lc*{12}{c}}
\toprule
Method & Params & \multicolumn{4}{c}{CIFAR-100} & \multicolumn{4}{c}{ImageNet-R} & \multicolumn{4}{c}{ImageNet-A} \\
\cmidrule(lr){3-6} \cmidrule(lr){7-10} \cmidrule(lr){11-14}
& & \multicolumn{2}{c}{$T=10$} & \multicolumn{2}{c}{$T=50$} & \multicolumn{2}{c}{$T=10$} & \multicolumn{2}{c}{$T=100$} & \multicolumn{2}{c}{$T=10$} & \multicolumn{2}{c}{$T=50$} \\
\cmidrule(lr){3-4} \cmidrule(lr){5-6} \cmidrule(lr){7-8} \cmidrule(lr){9-10} \cmidrule(lr){11-12} \cmidrule(lr){13-14}
& & $A_T$ & $F_T$ & $A_T$ & $F_T$ & $A_T$ & $F_T$ & $A_T$ & $F_T$ & $A_T$ & $F_T$ & $A_T$ & $F_T$ \\
\midrule
Seq-IA$^3$ & $0.08\text{M}$ & $84.40$ & $14.92$ & $76.65$ & $21.09$ & $69.09$ & $19.64$ & $65.21$ & $22.82$ & $58.84$ & $28.43$ & $57.79$ & $27.34$ \\
Joint-IA$^3$ & $0.08\text{M}$ & $92.14$ & $\text{-}$ & $92.14$ & $\text{-}$ & $78.50$ & $\text{-}$ & $78.50$ & $\text{-}$ & $72.19$ & $\text{-}$ & $72.19$ & $\text{-}$ \\
\midrule
L2P & $0.94\text{M}$ & $82.87$ & $7.48$ & $80.12$ & $9.61$ & $56.81$ & $6.10$ & $55.70$ & $12.09$ & $41.52$ & $20.73$ & $38.36$ & $27.22$ \\
DualPrompt & $0.95\text{M}$ & $87.74$ & $6.03$ & $83.05$ & $10.61$ & $66.70$ & $4.94$ & $63.36$ & $\underline{9.58}$ & $53.06$ & $10.73$ & $45.52$ & $22.27$ \\
CODA-Prompt & $3.84\text{M}$ & $85.38$ & $7.98$ & $71.73$ & $17.59$ & $70.22$ & $5.17$ & $54.43$ & $\mathbf{8.18}$ & $57.64$ & $9.11$ & $37.61$ & $29.09$ \\
O-LoRA & $0.44\text{M} \times T$ & $80.32$ & $19.55$ & $65.32$ & $34.61$ & $64.16$ & $24.32$ & $43.86$ & $45.85$ & $40.92$ & $43.67$ & $32.01$ & $57.72$ \\
HiDe-LoRA$^{\dagger}$ & $0.12\text{M} \times T$ & $86.24$ & $5.54$ & $68.76$ & $14.16$ & $70.87$ & $\mathbf{3.99}$ & $55.60$ & $10.34$ & $59.62$ & $\mathbf{6.19}$ & $52.82$ & $\mathbf{12.21}$ \\
InfLoRA & $0.29\text{M} \times T$ & $87.66$ & $9.23$ & $75.17$ & $22.28$ & $\underline{74.41}$ & $11.09$ & $\underline{66.62}$ & $20.29$ & $59.60$ & $14.95$ & $55.65$ & $23.89$ \\
EWC-LoRA & $0.37\text{M}$ & $\underline{88.36}$ & $\mathbf{4.51}$ & $\underline{85.53}$ & $\mathbf{5.86}$ & $71.42$ & $\underline{4.27}$ & $63.86$ & $9.97$ & $\underline{63.19}$ & $\underline{8.14}$ & $\underline{60.26}$ & $\underline{13.62}$ \\
\midrule
\textbf{EWC-IA$^3$ (Ours)} & \textbf{0.08M} & $\mathbf{89.17}$ & $\underline{5.14}$ & $\mathbf{85.93}$ & $\underline{8.47}$ & $\mathbf{75.61}$ & $5.44$ & $\mathbf{72.02}$ & $11.78$ & $\mathbf{67.83}$ & $13.01$ & $\mathbf{62.62}$ & $17.35$ \\
\bottomrule
\end{tabular}
\caption{Final average accuracy $A_T$ and average forgetting $F_T$ on the vision task streams. Bold and underline mark the best and second-best continual learning methods. $^{\dagger}$For HiDe-LoRA, we report the stronger results obtained with its native classifier.}
\label{tab:main-results}
\end{table*}

\textbf{Benchmarks and task streams.} We evaluate EWC-IA$^3$ on class-incremental task streams constructed from CIFAR-100 \citep{krizhevsky2009learning}, ImageNet-R \citep{hendrycks2021many}, and ImageNet-A \citep{hendrycks2021natural}. CIFAR-100 is divided into $T=10$ and $T=50$ tasks, ImageNet-R into $T=10$ and $T=100$ tasks, and ImageNet-A into $T=10$ and $T=50$ tasks. On ImageNet-A, we retain the 100 most frequent classes and discard classes with too few images to form train/test splits, such as classes with only 2--5 images. The vision-language experiments use the same three datasets, each split into $T=10$ tasks. Appendix~\ref{app:hyperparameters} details the dataset construction and task splits.

\textbf{Baselines.} In the vision experiments, we compare EWC-IA$^3$ with prompt-based methods (L2P, DualPrompt, and CODA-Prompt) and low-rank adaptation methods (O-LoRA, HiDe-LoRA, InfLoRA, and EWC-LoRA). Unlike standard diagonal EWC on LoRA's factors $(A,B)$, EWC-LoRA \citep{zheng2026ewclora} trains $(A,B)$ while applying the diagonal Fisher penalty to their full-size matrix product $\Delta W=BA$ to bypass factor coupling. In the vision-language experiments, we compare with MoE4CL, RAPF, CLAP4CLIP, ENGINE, and MindTheGap. All baselines use their official implementations. The vision baselines use the same number of epochs and batch size as our method, while retaining their recommended method-specific settings; the vision-language baselines follow their original training protocols. Appendix~\ref{app:hyperparameters} lists the exact settings. We also report Seq-IA$^3$ without EWC and Joint-IA$^3$, an offline upper bound trained jointly on all tasks and excluded from the ranking.

\textbf{Backbones and training protocols.} The vision experiments use a frozen ViT-B/16 backbone pretrained on ImageNet-21k \citep{dosovitskiy2021image}, and the vision-language experiments use a frozen CLIP ViT-B/16 model \citep{radford2021learning}. We inject IA$^3$ adapters into every Transformer block at the outputs of the query, key, value, and attention-output projections, the post-GELU FFN hidden activation, and the second FFN projection, adapting both the vision and text encoders in CLIP. Only the IA$^3$ parameters are trained, using Adam with a learning rate of $5\times10^{-4}$ and weight decay of $10^{-4}$ for 40 epochs per task on the vision streams and 10 epochs on the vision-language streams. All EWC-IA$^3$ experiments use the per-example Fisher estimator of Section~\ref{sec:fisher}.

\textbf{Evaluation.} Let $a_{t,i}$ denote the accuracy on task $i$ after training on task $t$. We report the final average accuracy $A_T=\frac{1}{T}\sum_{i=1}^{T} a_{T,i}$ \citep{lopez2017gradient} and the average forgetting $F_T=\frac{1}{T-1}\sum_{i=1}^{T-1}\bigl(\max_{t<T} a_{t,i}-a_{T,i}\bigr)$ \citep{chaudhry2018riemannian}, where higher $A_T$ and lower $F_T$ indicate better performance. All results are averaged over three seeds, with standard deviations reported in Appendix~\ref{app:results}.

The vision experiments use an NCM head unless stated otherwise. In the vision-language experiments, our IA$^3$ methods retain CLIP's native inference, assigning each image to the class whose text embedding is most similar. The specialized multimodal baselines use their original inference procedures, since inference design is integral to those methods. To evaluate how well CLIP's general recognition is preserved after continual adaptation, we report zero-shot accuracy on five held-out datasets: Food-101 \citep{bossard2014food}, Oxford-IIIT Pets \citep{parkhi2012cats}, Flowers-102 \citep{nilsback2008automated}, DTD \citep{cimpoi2014describing}, and Stanford Cars \citep{krause2013three}.

\subsection{Results on Vision Models}
\label{sec:vision_eval}

\begin{table*}[t]
\small
\centering
\setlength{\tabcolsep}{3.2pt}
\begin{tabular}{lc*{9}{c}}
\toprule
Method & Params & \multicolumn{3}{c}{CIFAR-100} & \multicolumn{3}{c}{ImageNet-R} & \multicolumn{3}{c}{ImageNet-A} \\
\cmidrule(lr){3-5} \cmidrule(lr){6-8} \cmidrule(lr){9-11}
& & $A_T$ & $F_T$ & ZS Avg. & $A_T$ & $F_T$ & ZS Avg. & $A_T$ & $F_T$ & ZS Avg. \\
\midrule
Seq-IA$^3$ & $0.14\text{M}$ & $79.94$ & $9.70$ & $\underline{68.40}$ & $\underline{81.32}$ & $6.37$ & $68.36$ & $\underline{67.74}$ & $8.85$ & $68.91$ \\
Joint-IA$^3$ & $0.14\text{M}$ & $87.39$ & $\text{-}$ & $67.39$ & $85.80$ & $\text{-}$ & $69.40$ & $73.71$ & $\text{-}$ & $69.22$ \\
\midrule
MoE4CL & $4.03\text{M}$ & $79.00$ & $9.66$ & $66.17$ & $80.67$ & $4.97$ & $67.08$ & $58.13$ & $\mathbf{5.95}$ & $\mathbf{69.70}$ \\
RAPF & $0.26\text{M}$ & $\mathbf{80.44}$ & $\mathbf{7.11}$ & $15.88$ & $80.48$ & $\mathbf{3.32}$ & $39.31$ & $61.50$ & $16.50$ & $8.36$ \\
CLAP4CLIP & $9.46\text{M}$ & $78.52$ & $10.00$ & $67.22$ & $79.23$ & $8.02$ & $\underline{69.08}$ & $66.65$ & $11.99$ & $68.37$ \\
ENGINE & $5.25\text{M}$ & $72.88$ & $14.76$ & $15.97$ & $76.75$ & $4.68$ & $31.39$ & $57.16$ & $11.48$ & $8.19$ \\
MindTheGap & $0.49\text{M}$ & $79.75$ & $11.31$ & $\mathbf{68.46}$ & $78.55$ & $8.82$ & $66.16$ & $66.01$ & $13.03$ & $66.17$ \\
\midrule
\textbf{EWC-IA$^3$ (Ours)} & \textbf{0.14M} & $\underline{80.15}$ & $\underline{8.55}$ & $68.22$ & $\mathbf{82.77}$ & $\underline{4.17}$ & $\mathbf{69.64}$ & $\mathbf{67.95}$ & $\underline{8.48}$ & $\underline{69.01}$ \\
\bottomrule
\end{tabular}
\caption{Continual learning and zero-shot transfer with CLIP. Bold and underline mark the best and second-best continual learning methods.}
\label{tab:multimodal-results}
\end{table*}

As shown in Table~\ref{tab:main-results}, without regularization Seq-IA$^3$ is already competitive with specialized continual learning methods. It retains a single $0.08$M adapter throughout each task stream, whereas O-LoRA, HiDe-LoRA, and InfLoRA retain separate task adapters whose total parameter counts grow with $T$. On the long ImageNet streams, Seq-IA$^3$ trails the strongest baseline by only $1.41$ points on ImageNet-R with $T=100$ and $2.47$ points on ImageNet-A with $T=50$, consistent with the analysis in Section~\ref{sec:geometry}.

Adding EWC consistently improves Seq-IA$^3$ across all six task streams, increasing final average accuracy by $4.77$--$9.28$ points and reducing average forgetting by $9.78$--$15.42$ points.

EWC-IA$^3$ achieves the highest final average accuracy among the continual learning methods in every setting and outperforms EWC-LoRA on all six task streams, exceeding the strongest baseline (InfLoRA) by up to $5.40$ points on ImageNet-R with $T=100$. The two regularizers handle parameter coupling in opposite ways. Because EWC-LoRA penalizes the product matrix $\Delta W=BA$, it constrains $14.2$M entries across the key and value projections, whereas EWC-IA$^3$ uses an adapter whose Fisher is already diagonal-dominant and penalizes its $0.08$M coordinates directly (Appendix~\ref{app:param-counts}). Constraining this larger space makes EWC-LoRA more stable but less plastic. Its lower average forgetting $F_T$ on all six streams therefore reflects lower peak accuracy on each task, whereas EWC-IA$^3$ adapts more strongly to new tasks and ends with higher final accuracy $A_T$ on every stream.

\subsection{Results on Vision-Language Models}
\label{sec:vl_eval}

Table~\ref{tab:multimodal-results} reports continual learning performance and zero-shot transfer accuracy on five held-out datasets. The ZS Avg. column reports the average across these five datasets; Table~\ref{tab:vl-zero-shot} in Appendix~\ref{app:results} gives the accuracy for each dataset.

As in the vision experiments, Seq-IA$^3$ is already highly competitive with specialized continual learning methods. It outperforms all external baselines on ImageNet-R and ImageNet-A and trails the strongest baseline (RAPF) on CIFAR-100 by only $0.50$ points.

EWC-IA$^3$ further improves accuracy and reduces forgetting on all three task streams, most notably on ImageNet-R, where $A_T$ rises from $81.32$ to $82.77$ and $F_T$ falls from $6.37$ to $4.17$.

Among continual learning methods, EWC-IA$^3$ achieves the highest final average accuracy on ImageNet-R and ImageNet-A and comes within $0.29$ points of RAPF on CIFAR-100, while training the fewest parameters of all compared methods ($0.14$M). At the same time, EWC-IA$^3$ preserves CLIP's pretrained generalization on the five held-out datasets, achieving the highest zero-shot average after ImageNet-R ($69.64$) and remaining competitive after CIFAR-100 ($68.22$) and ImageNet-A ($69.01$). By contrast, RAPF and ENGINE suffer sharp drops in zero-shot accuracy (for example, $15.88$ and $15.97$ after CIFAR-100), showing that their continual adaptation compromises general transfer.

\section{Analysis and Ablations}
\label{sec:analysis}

Section~\ref{sec:lora_vs_ia3} verifies Observation~\ref{as:diag} by measuring the Fisher structures of the frozen backbone, IA$^3$, and LoRA, and tests how this structural difference affects diagonal EWC. Section~\ref{sec:cross-task-eval} evaluates Observation~\ref{as:non-compounding} by measuring cross-task interference in Seq-IA$^3$ on both 10-task and 100-task streams. Section~\ref{sec:fisher_estimation_eval} ablates the Fisher estimator of Section~\ref{sec:fisher}, comparing per-example and batch-gradient estimation across $\lambda$.

\subsection{Adapter Fisher Structure and Diagonal EWC}
\label{sec:lora_vs_ia3}

Observation~\ref{as:diag} states that the activation-space Fisher of the frozen pretrained Transformer is diagonal-dominant. We measure its median absolute normalized off-diagonal entry (Eq.~\eqref{eq:normalized-backbone-fisher}). At the representative key and value projections of block 6 in the frozen ViT-B/16 backbone on CIFAR-100, this value is $0.026$, indicating weak correlation between different activation coordinates. Table~\ref{tab:curvature-depth} in Appendix~\ref{app:fisher-structure} reports the corresponding measurements across all Transformer depths and activation types, showing that the diagonal-dominant structure holds throughout the network, and Appendix~\ref{app:clip-fisher} confirms the same property for the frozen CLIP ViT-B/16 vision tower across all three datasets.

We next examine the Fisher structure induced by the two adapter parameterizations. We train IA$^3$ and rank-8 LoRA jointly on all CIFAR-100 classes and measure their parameter-space Fishers at the same key and value projections. Figure~\ref{fig:fisher-geometry} shows the resulting heatmaps. The IA$^3$ Fisher remains diagonal-dominant, with a median off-diagonal entry of $0.040$, consistent with Section~\ref{sec:formulations}. For LoRA, we quantify the coupling between the factors $A$ and $B$ by
\begin{equation}
\rho_{AB}
=
\frac{\lVert F_{AB}\rVert_F}
{\sqrt{\lVert F_{AA}\rVert_F\lVert F_{BB}\rVert_F}},
\end{equation}
which reaches $0.84$, indicating strong coupling between the two factors. On ImageNet-R and ImageNet-A as well, IA$^3$ retains the diagonal-dominant structure of the frozen backbone while LoRA introduces strong cross-factor coupling (Appendix~\ref{app:fisher-structure}, Figures~\ref{fig:fisher-geometry-imr} and~\ref{fig:fisher-geometry-ima}).

To test the consequence of this structural difference, we compare sequential training with online diagonal EWC applied directly to the trainable parameters of IA$^3$ and rank-8 LoRA (Table~\ref{tab:lora-vs-ia3}). Both adapters share the same training protocol and diagonal EWC objective, with IA$^3$ using the all-layer placement from the main experiments and LoRA using the standard K/V placement adopted by the LoRA baselines.

\begin{table}[t]
\centering
\small
\setlength{\tabcolsep}{3.5pt}
\begin{tabular}{llrrrrr}
\toprule
& & \multicolumn{2}{c}{Seq} & \multicolumn{2}{c}{+diag. EWC} & Joint \\
\cmidrule(lr){3-4} \cmidrule(lr){5-6}
Dataset & Adapter & $A_T$ & $F_T$ & $A_T$ & $F_T$ & $A_T$ \\
\midrule
CIFAR-100 & LoRA & $72.02$ & $29.39$ & $80.50$ & $19.10$ & $91.84$ \\
($T=10$) & IA$^3$ & $84.40$ & $14.92$ & $\mathbf{89.17}$ & $\mathbf{5.14}$ & $92.14$ \\
\midrule
CIFAR-100 & LoRA & $66.07$ & $33.48$ & $73.95$ & $24.82$ & $91.84$ \\
($T=50$) & IA$^3$ & $76.65$ & $21.09$ & $\mathbf{85.93}$ & $\mathbf{8.47}$ & $92.14$ \\
\midrule
ImageNet-R & LoRA & $41.77$ & $50.51$ & $57.28$ & $30.61$ & $80.10$ \\
($T=10$) & IA$^3$ & $69.09$ & $19.64$ & $\mathbf{75.61}$ & $\mathbf{5.44}$ & $78.50$ \\
\midrule
ImageNet-R & LoRA & $44.01$ & $49.11$ & $52.77$ & $34.67$ & $80.10$ \\
($T=100$) & IA$^3$ & $65.21$ & $22.82$ & $\mathbf{72.02}$ & $\mathbf{11.78}$ & $78.50$ \\
\midrule
ImageNet-A & LoRA & $21.81$ & $65.03$ & $50.19$ & $31.57$ & $70.10$ \\
($T=10$) & IA$^3$ & $58.84$ & $28.43$ & $\mathbf{67.83}$ & $\mathbf{13.01}$ & $72.19$ \\
\midrule
ImageNet-A & LoRA & $28.56$ & $60.22$ & $29.86$ & $58.08$ & $70.10$ \\
($T=50$) & IA$^3$ & $57.79$ & $27.34$ & $\mathbf{62.62}$ & $\mathbf{17.35}$ & $72.19$ \\
\bottomrule
\end{tabular}
\caption{Comparison of IA$^3$ and LoRA under the same diagonal-EWC objective across six task streams. Bold indicates the stronger EWC result for each task stream.}
\label{tab:lora-vs-ia3}
\end{table}

When trained jointly on all tasks, LoRA and IA$^3$ reach comparable accuracy on every dataset, showing similar adaptation capacity under this protocol. Diagonal EWC retains the dominant curvature of IA$^3$'s diagonal-dominant Fisher but discards LoRA's cross-factor blocks $F_{AB}$ and $F_{BA}$. Under sequential training with diagonal EWC, IA$^3$ finishes within $2.89$--$9.57$ points of joint training across the six task streams, whereas LoRA remains $11.34$--$40.24$ points below its joint reference.

\subsection{Non-Compounding Cross-Task Interference}
\label{sec:cross-task-eval}

To evaluate Observation~\ref{as:non-compounding}, we first compute the aggregate cross-task interference $\mathcal{I}^{(s)}$ from Eq.~\eqref{eq:drift-decomp} for each prior task on the CIFAR-100 stream with $T=10$ (Table~\ref{tab:cross-term}). Every value is negative, so the cross-task term reduces rather than amplifies the loss increase on each prior task.

\begin{table}[t]
\centering
\small
\setlength{\tabcolsep}{3pt}
\begin{tabular}{lcccccccc}
\toprule
$s$ & 1 & 2 & 3 & 4 & 5 & 6 & 7 & 8 \\
\midrule
$\mathcal{I}^{(s)}$ & $-1.2$ & $-5.3$ & $-4.1$ & $-3.2$ & $-3.4$ & $-3.2$ & $-0.8$ & $-0.3$ \\
\bottomrule
\end{tabular}
\caption{Cross-task interference $\mathcal{I}^{(s)}$ (in units of $10^{-3}$) between Seq-IA$^3$ updates for each prior task $s$ on CIFAR-100 with $T=10$. Task $s=9$ is omitted because only one update follows it.}
\label{tab:cross-term}
\end{table}

To test whether this behavior persists over a long horizon where the number of pairwise terms grows quadratically, Table~\ref{tab:cross-term-long} evaluates $\mathcal{I}^{(s)}$ on the 100-task ImageNet-R stream relative to the individual-update term $D(s)=\tfrac{1}{2}\sum_{t>s}\Delta_t^\top F^{(s)}\Delta_t$ in Eq.~\eqref{eq:drift-decomp}. Across the 98 prior tasks, $\mathcal{I}^{(s)}$ is negative for 91 tasks, with a median ratio $\mathcal{I}^{(s)}/D(s)$ of $-0.35$. Thus, later Seq-IA$^3$ updates do not become persistently aligned as the stream grows. Appendix~\ref{app:crossterm-clip} (Table~\ref{tab:cross-term-clip}) extends the same analysis to the three CLIP task streams, where $\mathcal{I}^{(s)}$ is likewise negative or approximately zero across prior tasks.

\begin{table}[t]
\centering
\small
\setlength{\tabcolsep}{5pt}
\begin{tabular}{lccccc}
\toprule
& & & \multicolumn{3}{c}{$\mathcal{I}^{(s)}/D(s)$} \\
\cmidrule(lr){4-6}
Stream & $T$ & $\mathcal{I}^{(s)}<0$ & median & min & max \\
\midrule
ImageNet-R & $100$ & $91/98$ & $-0.35$ & $-0.56$ & $+0.61$ \\
\bottomrule
\end{tabular}
\caption{Cross-task interference $\mathcal{I}^{(s)}$ relative to the individual-update term $D(s)=\tfrac{1}{2}\sum_{t>s}\Delta_t^\top F^{(s)}\Delta_t$ for Seq-IA$^3$ on the ImageNet-R vision stream with $T=100$. We report the number of negative interference terms and the median, minimum, and maximum of $\mathcal{I}^{(s)}/D(s)$ across the prior tasks. Task $s=99$ is omitted because the cross-task interference term requires at least two subsequent updates.}
\label{tab:cross-term-long}
\end{table}

\subsection{Per-Example Fisher Estimation}
\label{sec:fisher_estimation_eval}

As discussed in Section~\ref{sec:fisher}, the batch-gradient approximation underestimates the empirical Fisher through gradient cancellation, whereas IA$^3$'s per-example estimator computes the empirical Fisher exactly in a single backward pass.

Figure~\ref{fig:lambda} compares the two estimators on CIFAR-100 with $T=50$, ImageNet-R with $T=100$, and ImageNet-A with $T=50$. We sweep $\lambda$ over $\{1,3,10,30,100,300,1000\}$ and extend the sweep to $\{3000,10000,30000\}$ for the batch-gradient estimator, with Seq-IA$^3$ ($\lambda=0$) included as the unregularized reference. For each task stream, $\lambda$ is selected using validation data held out from the first few tasks and kept fixed for the remainder of the stream \citep{chaudhry2019efficient}.

For the per-example estimator, the optimal values are $\lambda=100$ on CIFAR-100 and $\lambda=30$ on ImageNet-R and ImageNet-A, matching the values used in Table~\ref{tab:main-results}. All three optima lie within $[30,100]$, and $\lambda=30$ alone comes within $0.6$ points of the best accuracy on every task stream.

With the batch-gradient approximation, the optimal $\lambda$ shifts upward by more than an order of magnitude to roughly $1000$--$10{,}000$ and varies across task streams. By avoiding gradient cancellation before squaring, the per-example estimator removes this scale distortion and substantially narrows the hyperparameter search required to tune $\lambda$.

\FloatBarrier

\section{Conclusion}

We show that adapter parameterization is a primary determinant of forgetting in continual PEFT. A frozen pretrained Transformer has a diagonal-dominant activation-space Fisher; IA$^3$ preserves this structure through coordinate-wise scaling, whereas LoRA's $BA$ factorization introduces cross-factor coupling that can overwrite earlier adaptations during sequential training. Seq-IA$^3$ is already competitive with specialized continual learning methods using a single fixed-size adapter, and its cross-task interference is non-positive for nearly all prior tasks. EWC-IA$^3$ builds on this geometry with online diagonal EWC and an exact per-example Fisher estimator, achieving the highest final average accuracy among the compared continual learning methods across the six vision task streams while retaining strong zero-shot transfer in CLIP. These results establish adapter parameterization as a central design choice for continual PEFT. Extending this analysis to continual language-model adaptation is a natural next step.

\section*{Acknowledgments}
This research was partially supported by the FIS2 Grant from the Italian Ministry of University and Research (MUR), Grant No.~FIS2023-03382, under the project ``Continual, Decentralized Compositionality for Sustainable Artificial Intelligence'' with Prof.~Vincenzo Lomonaco serving as Principal Investigator (PI). AC acknowledges support for the CoEvolution project, funded by EU Horizon 2020 under GA n 101168559.
We acknowledge ISCRA for awarding this project access to the LEONARDO supercomputer, owned by the EuroHPC Joint Undertaking, hosted by CINECA (Italy).

\bibliography{reference}

\clearpage
\appendix
\begin{center}
{\LARGE Technical Appendix}\\[4pt]
{\large EWC-IA3: Adapter Geometry Determines Forgetting in Continual Parameter-Efficient Fine-Tuning}
\end{center}
\section{Fisher Structure and Cross-Task Interference}
\label{app:fisher}

\subsection{Fisher Structure of ViT-B/16}
\label{app:fisher-structure}

\begin{figure}[hb]
\centering
\includegraphics[width=\columnwidth]{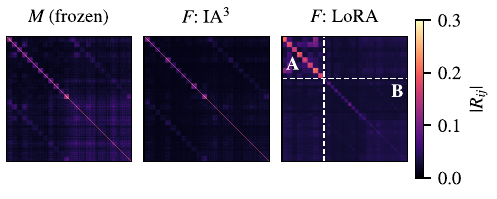}
\caption{Fisher structure induced by adapter parameterization on ImageNet-R. Absolute normalized Fisher entries for the frozen representation, IA$^3$, and LoRA at the key and value projections of block 6 in ViT-B/16. As in Figure~\ref{fig:fisher-geometry}, both adapters use the same K/V-only placement. The IA$^3$ Fisher remains diagonal-dominant, with a median off-diagonal entry of $0.015$, while the cross-factor coupling of the LoRA Fisher reaches $\rho_{AB}=0.61$.}
\label{fig:fisher-geometry-imr}
\end{figure}

\begin{figure}[ht]
\centering
\includegraphics[width=\columnwidth]{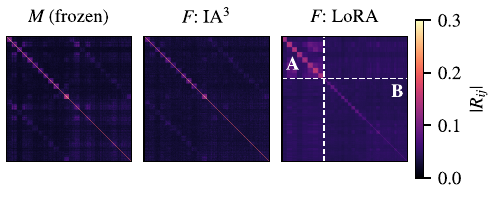}
\caption{Fisher structure induced by adapter parameterization on ImageNet-A. Absolute normalized Fisher entries for the frozen representation, IA$^3$, and LoRA at the key and value projections of block 6 in ViT-B/16. As in Figure~\ref{fig:fisher-geometry}, both adapters use the same K/V-only placement. The IA$^3$ Fisher remains diagonal-dominant, with a median off-diagonal entry of $0.026$, while the cross-factor coupling of the LoRA Fisher reaches $\rho_{AB}=0.73$.}
\label{fig:fisher-geometry-ima}
\end{figure}

Table~\ref{tab:curvature-depth} reports the median normalized off-diagonal entries of the frozen backbone's activation-space Fisher across Transformer blocks and activation types on CIFAR-100. These measurements cover the full IA$^3$ placement used in our vision experiments. Figures~\ref{fig:fisher-geometry-imr} and~\ref{fig:fisher-geometry-ima} extend the matched K/V-only comparison of Figure~\ref{fig:fisher-geometry} to ImageNet-R and ImageNet-A.

\begin{table}[b]
\centering
\small
\setlength{\tabcolsep}{4pt}
\begin{tabular}{lcccc}
\toprule
Block & attn\_qkv & attn\_proj & fc2 & ffn\_hidden \\
\midrule
0  & 0.087 & 0.073 & 0.082 & 0.101 \\
1  & 0.074 & 0.092 & 0.089 & 0.088 \\
2  & 0.069 & 0.090 & 0.067 & 0.072 \\
3  & 0.048 & 0.063 & 0.055 & 0.072 \\
4  & 0.034 & 0.050 & 0.050 & 0.066 \\
5  & 0.026 & 0.043 & 0.049 & 0.060 \\
6  & 0.025 & 0.042 & 0.043 & 0.068 \\
7  & 0.020 & 0.037 & 0.040 & 0.043 \\
8  & 0.018 & 0.027 & 0.040 & 0.008 \\
9  & 0.017 & 0.031 & 0.076 & 0.003 \\
10 & 0.014 & 0.043 & 0.085 & 0.005 \\
11 & 0.017 & 0.037 & 0.058 & 0.074 \\
\bottomrule
\end{tabular}
\caption{Median normalized off-diagonal $|R_{ij}|$ ($i\neq j$) of the activation-space Fisher of the frozen ViT-B/16 backbone on CIFAR-100, by activation type and Transformer block. The measurements cover the full IA$^3$ placement used in the vision experiments, with \texttt{attn\_qkv} including the query, key, and value projections.}
\label{tab:curvature-depth}
\end{table}

\subsection{Frozen CLIP ViT-B/16 Fisher Structure}
\label{app:clip-fisher}

\begin{figure}[ht]
\centering
\includegraphics[width=\columnwidth]{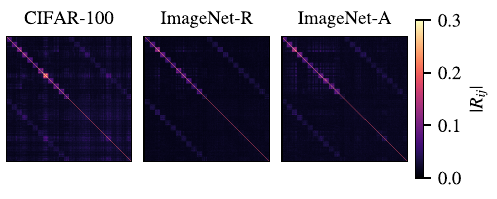}
\caption{Fisher structure of the frozen CLIP vision tower. Absolute
normalized Fisher entries at the key and value projections of block 6 of the
CLIP ViT-B/16 vision tower, measured with all gates at identity and no
training. The frozen backbone is diagonal-dominant on all three datasets.}
\label{fig:clip-fisher}
\end{figure}

To test whether the diagonal-dominant structure of Observation~\ref{as:diag} is
specific to the supervised ViT-B/16 backbone, we repeat the frozen-backbone
measurement on CLIP ViT-B/16, whose pretraining objective and data differ. With
IA$^3$ gates held at identity on both encoders and no training anywhere, we
measure the empirical activation-space Fisher by averaging per-sample
contributions under the CLIP image--class-prompt classification loss.
Figure~\ref{fig:clip-fisher} shows the resulting matrices at the
key and value projections of block 6 of the vision tower, with median
off-diagonal entries of $0.019$, $0.014$, and $0.016$ on CIFAR-100, ImageNet-R,
and ImageNet-A. Table~\ref{tab:clip-curvature-depth} reports the corresponding
measurements across all vision-tower blocks. The text tower was measured under
the same protocol. We do not report the text-tower Fisher because its inputs are
restricted to the fixed class prompts, making its correlation structure
dependent on the prompt set and not directly comparable to the vision-tower
measurements.

\begin{table}[ht]
\centering
\small
\setlength{\tabcolsep}{4pt}
\begin{tabular}{lccc}
\toprule
Block & attn & ffn\_hidden & mlp\_proj \\
\midrule
0  & 0.030 & 0.055 & 0.033 \\
1  & 0.042 & 0.103 & 0.045 \\
2  & 0.043 & 0.068 & 0.046 \\
3  & 0.035 & 0.048 & 0.034 \\
4  & 0.026 & 0.043 & 0.031 \\
5  & 0.020 & 0.041 & 0.029 \\
6  & 0.019 & 0.044 & 0.028 \\
7  & 0.019 & 0.040 & 0.029 \\
8  & 0.018 & 0.035 & 0.032 \\
9  & 0.022 & 0.027 & 0.037 \\
10 & 0.028 & 0.037 & 0.044 \\
11 & 0.024 & 0.073 & 0.052 \\
\bottomrule
\end{tabular}
\caption{Median normalized off-diagonal $|R_{ij}|$ ($i\neq j$) of the empirical
activation-space Fisher of the frozen CLIP ViT-B/16 vision tower on CIFAR-100, by site and
Transformer block. \texttt{attn} covers the fused query, key, value, and output
scaling; \texttt{ffn\_hidden} the post-GELU hidden activations;
\texttt{mlp\_proj} the MLP output projection.}
\label{tab:clip-curvature-depth}
\end{table}

\subsection{Cross-Task Interference on Vision-Language Task Streams}
\label{app:crossterm-clip}

Table~\ref{tab:cross-term-clip} extends the cross-task interference analysis of Section~\ref{sec:cross-task-eval} to CLIP, with IA$^3$ applied to both encoders, on all three datasets with $T=10$.

\begin{table}[ht]
\centering
\small
\setlength{\tabcolsep}{3pt}
\resizebox{\columnwidth}{!}{%
\begin{tabular}{lcccccccc}
\toprule
$s$ & 1 & 2 & 3 & 4 & 5 & 6 & 7 & 8 \\
\midrule
CIFAR-100  & $-1.21$ & $-1.31$ & $-1.77$ & $-1.05$ & $-0.93$ & $-0.59$ & $-0.04$ & $+0.06$ \\
ImageNet-R & $-1.64$ & $-1.23$ & $-2.12$ & $-0.41$ & $-0.67$ & $-0.44$ & $+0.03$ & $-0.08$ \\
ImageNet-A & $-0.14$ & $-0.43$ & $-0.10$ & $-0.16$ & $-0.16$ & $+0.10$ & $-0.02$ & $-0.15$ \\
\bottomrule
\end{tabular}%
}
\caption{Cross-task interference $\mathcal{I}^{(s)}$ (in units of $10^{-3}$) between Seq-IA$^3$ updates on the three CLIP task streams with $T=10$, with IA$^3$ applied to both encoders. Task $s=9$ is omitted because the cross-task interference term requires at least two subsequent updates.}
\label{tab:cross-term-clip}
\end{table}

Across the three CLIP task streams, the cross-task interference is negative or approximately zero for every prior task, supporting Observation~\ref{as:non-compounding} in the multimodal setting as well.

\section{Efficiency of EWC-IA$^3$ versus EWC-LoRA}
\label{app:param-counts}

This section compares EWC-IA$^3$ with the EWC-LoRA baseline \citep{zheng2026ewclora} reported in Table~\ref{tab:main-results}. The controlled LoRA experiment in Table~\ref{tab:lora-vs-ia3}, denoted +EWC (LoRA), is a separate ablation that applies online diagonal EWC directly to LoRA's factors.

Both EWC-IA$^3$ and EWC-LoRA regularize a single shared adapter, but they retain Fisher information over different parameterizations. EWC-IA$^3$ stores $82{,}944$ adapter parameters and one diagonal Fisher value for each parameter. Because a diagonal Fisher over LoRA's factors does not capture their coupling, EWC-LoRA instead estimates importance over the full-dimensional update $\Delta W=BA$, retaining one Fisher value for each entry of the key and value projections. The resulting Fisher contains $14{,}155{,}776$ values, independent of the adapter rank. This requires $171\times$ as many Fisher values as EWC-IA$^3$ and $38\times$ as many values as EWC-LoRA's rank-10 adapter. Table~\ref{tab:param-counts} reports the adapter and Fisher storage of both methods. Classifier parameters are excluded because both methods use the shared NCM head.

\begin{table}[ht]
\centering
\small
\setlength{\tabcolsep}{4pt}
\begin{tabular}{lrr}
\toprule
Method & Adapter & Fisher \\
\midrule
EWC-IA$^3$ & $82{,}944$ & $82{,}944$ \\
EWC-LoRA (rank 10) & $368{,}640$ & $14{,}155{,}776$ \\
\bottomrule
\end{tabular}
\caption{Adapter parameters and Fisher values retained across tasks by EWC-IA$^3$ and EWC-LoRA \citep{zheng2026ewclora} on ViT-B/16.}
\label{tab:param-counts}
\end{table}

EWC-LoRA \citep{zheng2026ewclora} estimates its Fisher using the batch-gradient approximation of Eq.~\eqref{eq:batch-gradient-fisher}. Because this estimator averages gradients before squaring, cancellation between opposite-signed gradients reduces the Fisher scale and shifts the effective regularization strength upward, as discussed in Sections~\ref{sec:fisher} and~\ref{sec:fisher_estimation_eval}. EWC-LoRA searches over $\lambda\in[10^{1},10^{10}]$ and uses $\lambda=10^{7}$ on every stream. In contrast, EWC-IA$^3$ uses the per-example estimator, and its selected $\lambda$ values lie between 10 and 100 on the vision streams. Table~\ref{tab:lambda-per-stream} reports the selected values for EWC-IA$^3$, the controlled +EWC (LoRA) ablation, and EWC-LoRA.

\begin{table}[t]
\centering
\small
\setlength{\tabcolsep}{1.8pt}
\begin{tabular}{lcccccc}
\toprule
& \multicolumn{2}{c}{CIFAR-100} & \multicolumn{2}{c}{ImageNet-R} & \multicolumn{2}{c}{ImageNet-A} \\
\cmidrule(lr){2-3}\cmidrule(lr){4-5}\cmidrule(lr){6-7}
Method & $T{=}10$ & $T{=}50$ & $T{=}10$ & $T{=}100$ & $T{=}10$ & $T{=}50$ \\
\midrule
EWC-IA$^3$ (vision) & $100$ & $100$ & $30$ & $30$ & $10$ & $30$ \\
\makecell[l]{+EWC (LoRA)\\(controlled)} & $1000$ & $1000$ & $1000$ & $1000$ & $1000$ & $10$ \\
\makecell[l]{EWC-LoRA\\\citep{zheng2026ewclora}} & $10^{7}$ & $10^{7}$ & $10^{7}$ & $10^{7}$ & $10^{7}$ & $10^{7}$ \\
EWC-IA$^3$ (CLIP) & $10$ & -- & $30$ & -- & $3$ & -- \\
\bottomrule
\end{tabular}
\caption{Selected regularization strength $\lambda$ for EWC-IA$^3$, the controlled +EWC (LoRA) ablation, and EWC-LoRA. The vision-language experiments use only $T=10$.}
\label{tab:lambda-per-stream}
\end{table}

\section{Implementation and Hyperparameter Details}
\label{app:hyperparameters}

\subsection{Datasets and Task Streams}
The vision experiments use class-incremental streams constructed from CIFAR-100, ImageNet-R, and ImageNet-A. The standard streams contain 10 tasks, with 10, 20, and 10 classes per task, respectively. The corresponding long-horizon streams contain 50, 100, and 50 tasks, with two classes per task. The vision-language experiments use the 10-task streams.

Because ImageNet-R and ImageNet-A do not provide predefined training and test sets, we construct these splits ourselves. For ImageNet-R, we use seed 42 to randomly split all 30,000 images once into 24,000 training images and 6,000 test images.

For ImageNet-A, we retain the 100 most frequent classes, ensuring that every class contains at least 26 images. This removes classes with only 2--5 images, which cannot support the 50-task setting. We split each retained class into 80\% training and 20\% testing, resulting in 4,839 training images and 1,164 test images.

\subsection{IA$^3$ Methods}

\paragraph{Vision.}
The vision experiments use a frozen ViT-B/16 backbone pretrained on ImageNet-21k. IA$^3$ is applied at the placements described in Section~\ref{sec:setup}, initialized to the identity, and trained while the backbone remains fixed. We use Adam with a learning rate of $5\times10^{-4}$ and weight decay $10^{-4}$, training for 40 epochs per task with batch size 128, reduced to 24 for ImageNet-A.

The task loss is cross-entropy over cosine similarities between the normalized image features and the mini-batch class prototypes, with temperature $0.07$. Evaluation uses the NCM classifier described in Section~\ref{sec:setup}. These training settings are fixed across streams. Only the regularization strength $\lambda$ is selected using the validation procedure of Section~\ref{sec:fisher_estimation_eval}; the selected values are reported in Table~\ref{tab:lambda-per-stream}. Results are averaged over seeds 42, 43, and 44.

\paragraph{Vision-language.}
The vision-language experiments use a frozen CLIP ViT-B/16 model, with IA$^3$ applied to every Transformer block of both the vision and text encoders. Only the IA$^3$ parameters are trained. We use Adam with a learning rate of $5\times10^{-4}$, weight decay $10^{-4}$, and batch size 128 for 10 epochs per task.

Training minimizes cross-entropy over CLIP's image-text similarity logits for the classes in the current task. The EWC variant uses the same per-example Fisher estimator as in the vision experiments, with the regularization strengths reported in Table~\ref{tab:lambda-per-stream}. Results are averaged over seeds 42, 43, and 44.

\subsection{Controlled LoRA Comparison}
The LoRA adapter in Table~\ref{tab:lora-vs-ia3} has rank 8 and is applied to the key and value projections of every Transformer block. Training follows the IA$^3$ vision protocol. For +EWC (LoRA), we apply online diagonal EWC to LoRA's factors and estimate their importance using the batch-gradient estimator of Eq.~\eqref{eq:batch-gradient-fisher}. Table~\ref{tab:lambda-per-stream} reports the regularization strengths.

\subsection{Baseline Configurations}

\paragraph{Vision baselines.}
All vision baselines use Adam and are trained for 40 epochs per task with batch size 128, reduced to 24 for ImageNet-A, and evaluated over seeds 42, 43, and 44. For a conservative comparison, we report each baseline with its stronger evaluation head. The shared NCM head gives stronger results for every baseline except HiDe-LoRA, for which the native classifier performs better. Table~\ref{tab:baseline-hypers} reports the optimizer and method-specific settings used for each baseline.

\begin{table}[t]
\centering
\small
\setlength{\tabcolsep}{2.7pt}
\begin{tabular}{lccp{3.3cm}}
\toprule
Method & LR & WD & Additional settings \\
\midrule
L2P & $0.005$ & $0$ & pool 30, length 20, top-$k$ 5 \\
DualPrompt & $0.005$ & $0$ & pool 20, length 10, top-$k$ 2; G/E-Prompt at layers 0--1/2--4 \\
CODA-Prompt & $0.001$ & $0$ & cosine schedule; pool 100, length 8 \\
O-LoRA & $5\times10^{-4}$ & $10^{-4}$ & rank 8, $\alpha{=}16$, orthogonality weight 0.5 \\
HiDe-LoRA & $0.01$ & $0$ & rank 8, two-stage training \\
InfLoRA & $5\times10^{-4}$ & $0$ & rank 8, lr decay 0.1, per-task $k,v$ branches \\
\makecell[l]{EWC-LoRA\\\citep{zheng2026ewclora}} & $5\times10^{-4}$ & $0$ & rank 10, $\lambda{=}10^{7}$, $\gamma{=}1$, cosine schedule, classifier lr $5\times10^{-3}$; full-dimensional Fisher over $\Delta W$; ImageNet-R uses wd $0.005$, classifier lr $5\times10^{-4}$ \\
\bottomrule
\end{tabular}
\caption{Hyperparameters used for the vision baselines. LR and WD denote learning rate and weight decay.}
\label{tab:baseline-hypers}
\end{table}

\paragraph{Vision-language baselines.}
The vision-language baselines use a frozen CLIP ViT-B/16 backbone on the $T=10$ streams. Because their training procedures are part of their respective methods, we retain each baseline's original optimizer, schedule, number of epochs, and batch size. These settings are reported in Table~\ref{tab:vl-baseline-hypers}.

\begin{table*}[p]
\centering
\small
\setlength{\tabcolsep}{3pt}
\begin{tabular}{lccccp{6cm}}
\toprule
Method & Optimizer & LR & WD & Epochs & Additional settings \\
\midrule
MoE4CL & AdamW & $10^{-3}$ & $0$ & $1$ & MoE adapters; cosine schedule; batch 128 \\
RAPF & Adam & $10^{-3}$ & $0$ & $15$ & step schedule, milestones 4, 10; batch 100 \\
CLAP4CLIP & Adam & $10^{-3}$ & $0$ & $5$ & 32 variational prompts; batch 32 \\
ENGINE & SGD & $0.05$ & $0.05$ & $10$ & min-lr 0; text-descriptor re-ranking; batch 64 \\
MindTheGap & Adam & $10^{-3}$ & $0$ & $20$ & visual classifier: 3 epochs at lr $5{\times}10^{-4}$; batch 128 \\
\bottomrule
\end{tabular}
\caption{Hyperparameters used for the vision-language baselines. LR, WD, and Epochs denote learning rate, weight decay, and epochs per task.}
\label{tab:vl-baseline-hypers}
\end{table*}

\subsection{Computing Infrastructure}
Each experiment was run on a single NVIDIA A100 GPU with 64\,GB of memory, using 8 CPU cores and 32\,GB of host memory. The software environment used Red Hat Enterprise Linux 8.8, Python 3.12.3, PyTorch 2.8.0, and CUDA 12.8.

\section{Detailed Experimental Results}
\label{app:results}

Tables~\ref{tab:vision-three-seed} and~\ref{tab:lora-three-seed} provide the three-seed results for the vision experiments, corresponding to Tables~\ref{tab:main-results} and~\ref{tab:lora-vs-ia3}, respectively. Table~\ref{tab:vl-three-seed} expands the vision-language results of Table~\ref{tab:multimodal-results}, while Table~\ref{tab:vl-zero-shot} breaks down the zero-shot averages across the five held-out datasets.

\begin{table*}[p]
\centering
\small
\setlength{\tabcolsep}{4pt}
\begin{tabular}{lcccccc}
\toprule
Method & \multicolumn{2}{c}{CIFAR-100} & \multicolumn{2}{c}{ImageNet-R} & \multicolumn{2}{c}{ImageNet-A} \\
\cmidrule(lr){2-3}\cmidrule(lr){4-5}\cmidrule(lr){6-7}
& $T=10$ & $T=50$ & $T=10$ & $T=100$ & $T=10$ & $T=50$ \\
\midrule
\multicolumn{7}{l}{\textbf{Final average accuracy $A_T$}} \\
Seq-IA$^3$   & $84.40{\pm}0.15$ & $76.65{\pm}0.73$ & $69.09{\pm}0.07$ & $65.21{\pm}0.22$ & $58.84{\pm}1.15$ & $57.79{\pm}0.67$ \\
Joint-IA$^3$ & $92.14{\pm}0.13$ & $92.14{\pm}0.13$ & $78.50{\pm}0.22$ & $78.50{\pm}0.22$ & $72.19{\pm}0.05$ & $72.19{\pm}0.05$ \\
\midrule
L2P           & $82.87{\pm}0.25$ & $80.12{\pm}0.78$ & $56.81{\pm}0.30$ & $55.70{\pm}0.75$ & $41.52{\pm}1.91$ & $38.36{\pm}2.13$ \\
DualPrompt    & $87.74{\pm}0.13$ & $83.05{\pm}0.36$ & $66.70{\pm}0.18$ & $63.36{\pm}0.17$ & $53.06{\pm}0.21$ & $45.52{\pm}2.23$ \\
CODA-Prompt   & $85.38{\pm}1.09$ & $71.73{\pm}3.54$ & $70.22{\pm}0.40$ & $54.43{\pm}0.16$ & $57.64{\pm}1.18$ & $37.61{\pm}1.88$ \\
O-LoRA        & $80.32{\pm}0.65$ & $65.32{\pm}4.22$ & $64.16{\pm}1.06$ & $43.86{\pm}3.52$ & $40.92{\pm}1.56$ & $32.01{\pm}1.64$ \\
HiDe-LoRA$^{\dagger}$ & $86.24{\pm}0.33$ & $68.76{\pm}4.75$ & $70.87{\pm}0.40$ & $55.60{\pm}1.63$ & $59.62{\pm}0.51$ & $52.82{\pm}0.51$ \\
InfLoRA       & $87.66{\pm}0.15$ & $75.17{\pm}1.74$ & $74.41{\pm}0.18$ & $66.62{\pm}1.20$ & $59.60{\pm}0.64$ & $55.65{\pm}0.95$ \\
EWC-LoRA      & $88.36{\pm}0.16$ & $85.53{\pm}0.39$ & $71.42{\pm}0.42$ & $63.86{\pm}0.61$ & $63.19{\pm}0.90$ & $60.26{\pm}0.67$ \\
\textbf{EWC-IA$^3$ (Ours)} & $89.17{\pm}0.22$ & $85.93{\pm}0.21$ & $75.61{\pm}0.11$ & $72.02{\pm}0.06$ & $67.83{\pm}0.59$ & $62.62{\pm}0.64$ \\
\midrule
\multicolumn{7}{l}{\textbf{Average forgetting $F_T$}} \\
Seq-IA$^3$   & $14.92{\pm}0.21$ & $21.09{\pm}0.70$ & $19.64{\pm}0.10$ & $22.82{\pm}0.41$ & $28.43{\pm}1.44$ & $27.34{\pm}1.01$ \\
Joint-IA$^3$ & \multicolumn{6}{c}{--} \\
\midrule
L2P           & $7.48{\pm}0.26$ & $9.61{\pm}1.16$ & $6.10{\pm}0.28$ & $12.09{\pm}0.59$ & $20.73{\pm}2.06$ & $27.22{\pm}2.71$ \\
DualPrompt    & $6.03{\pm}0.10$ & $10.61{\pm}0.48$ & $4.94{\pm}0.27$ & $9.58{\pm}0.06$ & $10.73{\pm}1.65$ & $22.27{\pm}2.71$ \\
CODA-Prompt   & $7.98{\pm}1.32$ & $17.59{\pm}4.08$ & $5.17{\pm}0.50$ & $8.18{\pm}0.06$ & $9.11{\pm}0.92$ & $29.09{\pm}1.62$ \\
O-LoRA        & $19.55{\pm}0.70$ & $34.61{\pm}4.27$ & $24.32{\pm}0.91$ & $45.85{\pm}3.54$ & $43.67{\pm}1.61$ & $57.72{\pm}2.37$ \\
HiDe-LoRA$^{\dagger}$ & $5.54{\pm}0.29$ & $14.16{\pm}3.37$ & $3.99{\pm}0.26$ & $10.34{\pm}0.67$ & $6.19{\pm}0.46$ & $12.21{\pm}1.15$ \\
InfLoRA       & $9.23{\pm}0.21$ & $22.28{\pm}2.14$ & $11.09{\pm}0.34$ & $20.29{\pm}1.83$ & $14.95{\pm}1.13$ & $23.89{\pm}1.27$ \\
EWC-LoRA      & $4.51{\pm}0.09$ & $5.86{\pm}0.27$ & $4.27{\pm}0.36$ & $9.97{\pm}0.87$ & $8.14{\pm}0.43$ & $13.62{\pm}0.82$ \\
\textbf{EWC-IA$^3$ (Ours)} & $5.14{\pm}0.10$ & $8.47{\pm}0.19$ & $5.44{\pm}0.19$ & $11.78{\pm}0.09$ & $13.01{\pm}1.12$ & $17.35{\pm}0.51$ \\
\bottomrule
\end{tabular}
\caption{Three-seed vision results corresponding to Table~\ref{tab:main-results}. Each entry reports the mean and standard deviation over seeds 42, 43, and 44. $^{\dagger}$HiDe-LoRA uses its native classifier.}
\label{tab:vision-three-seed}
\end{table*}

\begin{table*}[p]
\centering
\small
\setlength{\tabcolsep}{4pt}
\begin{tabular}{lcccccc}
\toprule
Method & \multicolumn{2}{c}{CIFAR-100} & \multicolumn{2}{c}{ImageNet-R} & \multicolumn{2}{c}{ImageNet-A} \\
\cmidrule(lr){2-3}\cmidrule(lr){4-5}\cmidrule(lr){6-7}
& $T=10$ & $T=50$ & $T=10$ & $T=100$ & $T=10$ & $T=50$ \\
\midrule
\multicolumn{7}{l}{\textbf{Final average accuracy $A_T$}} \\
Seq-LoRA    & $72.02{\pm}3.58$ & $66.07{\pm}2.18$ & $41.77{\pm}0.44$ & $44.01{\pm}1.65$ & $21.81{\pm}2.81$ & $28.56{\pm}1.11$ \\
+EWC (LoRA) & $80.50{\pm}0.52$ & $73.95{\pm}0.46$ & $57.28{\pm}2.92$ & $52.77{\pm}4.12$ & $50.19{\pm}1.01$ & $29.86{\pm}1.51$ \\
\midrule
\multicolumn{7}{l}{\textbf{Average forgetting $F_T$}} \\
Seq-LoRA    & $29.39{\pm}3.96$ & $33.48{\pm}2.05$ & $50.51{\pm}0.61$ & $49.11{\pm}1.47$ & $65.03{\pm}2.50$ & $60.22{\pm}1.24$ \\
+EWC (LoRA) & $19.10{\pm}0.51$ & $24.82{\pm}0.54$ & $30.61{\pm}3.29$ & $34.67{\pm}4.47$ & $31.57{\pm}2.46$ & $58.08{\pm}1.30$ \\
\bottomrule
\end{tabular}
\caption{Three-seed statistics for the controlled LoRA comparison in Table~\ref{tab:lora-vs-ia3}. Each entry reports the mean and standard deviation over seeds 42, 43, and 44. The corresponding IA$^3$ results appear in Table~\ref{tab:vision-three-seed}.}
\label{tab:lora-three-seed}
\end{table*}

\begin{table*}[p]
\centering
\scriptsize
\setlength{\tabcolsep}{3.8pt}
\begin{tabular}{lc*{9}{c}}
\toprule
Method & Params & \multicolumn{3}{c}{CIFAR-100} & \multicolumn{3}{c}{ImageNet-R} & \multicolumn{3}{c}{ImageNet-A} \\
\cmidrule(lr){3-5} \cmidrule(lr){6-8} \cmidrule(lr){9-11}
& & $A_T$ & $F_T$ & ZS Avg. & $A_T$ & $F_T$ & ZS Avg. & $A_T$ & $F_T$ & ZS Avg. \\
\midrule
Seq-IA$^3$ & $0.14\text{M}$ & $79.94{\pm}0.20$ & $9.70{\pm}0.27$ & $68.40{\pm}0.15$ & $81.32{\pm}0.03$ & $6.37{\pm}0.08$ & $68.36{\pm}0.14$ & $67.74{\pm}0.17$ & $8.85{\pm}0.26$ & $68.91{\pm}0.11$ \\
Joint-IA$^3$ & $0.14\text{M}$ & $87.39{\pm}0.18$ & $--$ & $67.39{\pm}0.17$ & $85.80{\pm}0.06$ & $--$ & $69.40{\pm}0.08$ & $73.71{\pm}0.09$ & $--$ & $69.22{\pm}0.08$ \\
\midrule
MoE4CL & $4.03\text{M}$ & $79.00{\pm}0.62$ & $9.66{\pm}0.21$ & $66.17{\pm}1.37$ & $80.67{\pm}0.25$ & $4.97{\pm}0.29$ & $67.08{\pm}0.09$ & $58.13{\pm}0.24$ & $5.95{\pm}0.38$ & $69.70{\pm}0.04$ \\
RAPF & $0.26\text{M}$ & $80.44{\pm}0.07$ & $7.11{\pm}0.25$ & $15.88{\pm}1.20$ & $80.48{\pm}0.31$ & $3.32{\pm}0.24$ & $39.31{\pm}1.30$ & $61.50{\pm}1.53$ & $16.50{\pm}2.12$ & $8.36{\pm}1.20$ \\
CLAP4CLIP & $9.46\text{M}$ & $78.52{\pm}0.25$ & $10.00{\pm}0.12$ & $67.22{\pm}0.56$ & $79.23{\pm}0.27$ & $8.02{\pm}0.10$ & $69.08{\pm}0.44$ & $66.65{\pm}0.33$ & $11.99{\pm}0.27$ & $68.37{\pm}0.08$ \\
ENGINE & $5.25\text{M}$ & $72.88{\pm}0.11$ & $14.76{\pm}0.10$ & $15.97{\pm}0.27$ & $76.75{\pm}0.18$ & $4.68{\pm}0.19$ & $31.39{\pm}0.20$ & $57.16{\pm}0.54$ & $11.48{\pm}0.32$ & $8.19{\pm}0.29$ \\
MindTheGap & $0.49\text{M}$ & $79.75{\pm}0.16$ & $11.31{\pm}0.65$ & $68.46{\pm}0.49$ & $78.55{\pm}0.40$ & $8.82{\pm}0.78$ & $66.16{\pm}0.32$ & $66.01{\pm}1.06$ & $13.03{\pm}1.14$ & $66.17{\pm}0.18$ \\
EWC-IA$^3$ & $0.14\text{M}$ & $80.15{\pm}0.29$ & $8.55{\pm}0.41$ & $68.22{\pm}0.17$ & $82.77{\pm}0.14$ & $4.17{\pm}0.10$ & $69.64{\pm}0.09$ & $67.95{\pm}0.27$ & $8.48{\pm}0.09$ & $69.01{\pm}0.15$ \\
\bottomrule
\end{tabular}
\caption{Three-seed vision-language results corresponding to Table~\ref{tab:multimodal-results}. Each entry reports the mean and standard deviation over seeds 42, 43, and 44. Params denotes the retained adaptation parameters, excluding the frozen backbone, and ZS Avg. denotes the average zero-shot accuracy across the five held-out datasets.}
\label{tab:vl-three-seed}
\end{table*}

\begin{table*}[p]
\centering
\small
\setlength{\tabcolsep}{6pt}
\begin{tabular}{lccccc}
\toprule
Method & Food-101 & Oxford-IIIT Pets & Flowers-102 & DTD & Stanford Cars \\
\midrule
\multicolumn{6}{l}{\textbf{Source: CIFAR-100}} \\
Seq-IA$^3$ & $85.22{\pm}0.02$ & $87.99{\pm}0.07$ & $67.49{\pm}0.12$ & $43.19{\pm}0.42$ & $58.12{\pm}0.37$ \\
Joint-IA$^3$ & $84.70{\pm}0.11$ & $85.28{\pm}0.24$ & $66.01{\pm}0.54$ & $42.16{\pm}0.25$ & $58.81{\pm}0.26$ \\
MoE4CL & $86.34{\pm}0.48$ & $80.74{\pm}2.52$ & $67.56{\pm}1.24$ & $40.44{\pm}0.67$ & $55.75{\pm}2.15$ \\
RAPF & $19.20{\pm}1.45$ & $28.11{\pm}3.73$ & $10.95{\pm}0.53$ & $13.83{\pm}1.33$ & $7.33{\pm}1.99$ \\
CLAP4CLIP & $86.26{\pm}0.52$ & $83.67{\pm}1.49$ & $62.67{\pm}1.21$ & $42.09{\pm}1.25$ & $61.41{\pm}0.33$ \\
ENGINE & $19.45{\pm}0.06$ & $21.08{\pm}0.95$ & $16.52{\pm}0.45$ & $13.21{\pm}0.34$ & $9.58{\pm}0.34$ \\
MindTheGap & $86.01{\pm}0.83$ & $87.11{\pm}0.12$ & $66.48{\pm}1.12$ & $44.10{\pm}0.35$ & $58.59{\pm}0.23$ \\
EWC-IA$^3$ & $85.67{\pm}0.17$ & $87.89{\pm}0.19$ & $67.30{\pm}0.57$ & $43.25{\pm}0.18$ & $57.01{\pm}0.07$ \\
\midrule
\multicolumn{6}{l}{\textbf{Source: ImageNet-R}} \\
Seq-IA$^3$ & $86.19{\pm}0.08$ & $87.63{\pm}0.22$ & $66.01{\pm}0.36$ & $43.16{\pm}0.37$ & $58.84{\pm}0.21$ \\
Joint-IA$^3$ & $86.96{\pm}0.03$ & $89.23{\pm}0.37$ & $67.18{\pm}0.13$ & $42.34{\pm}0.28$ & $61.29{\pm}0.14$ \\
MoE4CL & $85.24{\pm}0.11$ & $84.93{\pm}0.23$ & $61.48{\pm}0.28$ & $43.81{\pm}0.51$ & $59.97{\pm}0.63$ \\
RAPF & $43.84{\pm}1.63$ & $69.80{\pm}1.56$ & $32.05{\pm}3.83$ & $24.11{\pm}1.68$ & $26.74{\pm}0.75$ \\
CLAP4CLIP & $86.64{\pm}0.65$ & $87.78{\pm}0.99$ & $66.48{\pm}1.40$ & $42.15{\pm}0.19$ & $62.36{\pm}0.38$ \\
ENGINE & $37.19{\pm}0.34$ & $59.23{\pm}0.35$ & $22.40{\pm}0.24$ & $20.80{\pm}0.16$ & $17.32{\pm}0.67$ \\
MindTheGap & $83.35{\pm}0.43$ & $85.32{\pm}1.00$ & $64.54{\pm}0.97$ & $40.80{\pm}0.88$ & $56.83{\pm}0.29$ \\
EWC-IA$^3$ & $87.82{\pm}0.06$ & $88.68{\pm}0.27$ & $66.51{\pm}0.28$ & $43.88{\pm}0.11$ & $61.31{\pm}0.06$ \\
\midrule
\multicolumn{6}{l}{\textbf{Source: ImageNet-A}} \\
Seq-IA$^3$ & $87.39{\pm}0.06$ & $86.67{\pm}0.16$ & $66.57{\pm}0.41$ & $42.29{\pm}0.09$ & $61.63{\pm}0.08$ \\
Joint-IA$^3$ & $87.64{\pm}0.02$ & $87.58{\pm}0.07$ & $68.48{\pm}0.24$ & $40.89{\pm}0.22$ & $61.50{\pm}0.17$ \\
MoE4CL & $87.93{\pm}0.06$ & $87.33{\pm}0.06$ & $66.03{\pm}0.14$ & $43.72{\pm}0.00$ & $63.47{\pm}0.11$ \\
RAPF & $11.74{\pm}0.10$ & $11.30{\pm}1.35$ & $7.01{\pm}4.47$ & $7.55{\pm}1.88$ & $4.19{\pm}1.74$ \\
CLAP4CLIP & $86.28{\pm}0.45$ & $85.78{\pm}0.53$ & $65.30{\pm}1.85$ & $41.97{\pm}0.23$ & $62.55{\pm}1.14$ \\
ENGINE & $8.24{\pm}0.68$ & $11.88{\pm}0.40$ & $9.66{\pm}1.23$ & $9.01{\pm}0.46$ & $2.17{\pm}0.36$ \\
MindTheGap & $84.26{\pm}0.74$ & $84.89{\pm}0.94$ & $63.97{\pm}1.25$ & $41.51{\pm}0.25$ & $56.20{\pm}0.23$ \\
EWC-IA$^3$ & $87.51{\pm}0.08$ & $86.82{\pm}0.13$ & $66.94{\pm}0.53$ & $42.07{\pm}0.28$ & $61.71{\pm}0.13$ \\
\bottomrule
\end{tabular}
\caption{Zero-shot accuracy on the five held-out datasets after training on CIFAR-100, ImageNet-R, or ImageNet-A. Each entry reports the mean and standard deviation over seeds 42, 43, and 44.}
\label{tab:vl-zero-shot}
\end{table*}

\end{document}